\documentclass{article}
\pdfoutput=1
\usepackage[margin=1in]{geometry} 
\usepackage{graphicx}
\usepackage{multirow}
\usepackage{amsmath}
\usepackage{amssymb} 
\usepackage{xcolor}    
\usepackage{tikz}
\usepackage{float}
\usepackage{tabularx}
\usepackage{ragged2e}  
\usetikzlibrary{arrows.meta, positioning, shapes.geometric}
\DeclareUnicodeCharacter{200B}{}
\usepackage{booktabs}
\usepackage{caption}

\title{Predicting Sepsis in Low-Resource Environments: A Deployable, Light Mixture-of-Experts Model}
\author{Shayan Bijad, M. Amin Khalilpour, Maryam Lotfi Shahreza, Iyad Sultan}
\date{\today}

\begin{document}

\maketitle
\begin{abstract}
\textbf{Background:} Sepsis is one of the leading causes of death inside and outside of hospital settings worldwide. Predicting sepsis upon arrival to any clinical setting, even by hours or days, would save many lives. Since lab results require equipment and take hours to process, and vital data may be sparse or not recorded regularly in all medical environments, there is an urgent need for a deployable machine learning model capable of predicting sepsis using only vital signs, chief complaints, and patient medical history. This research was conducted to develop a model that operates within the first 30 minutes of a patient's arrival, utilizing recorded vitals and chief complaints to output a sepsis risk probability.

\textbf{Methods:} We developed a tri-modal meta-ensemble called SEER (Sepsis Early Ensemble Risk). SEER was trained on a rigorously curated cohort from MIMIC-IV-ED data ($N = 412,258$; 1.76\% sepsis prevalence---excluding patients with clinician suspicion or sepsis onset within the first 4 hours of arrival to isolate early predictive signals) using a strict patient-level split across Train-Base ($N = 280,898$), Train-Meta ($N = 49,570$), and Blind Internal Validation ($N = 81,790$; 1.74\% prevalence). We performed dual external validation across independent encounters from the Stanford MC-MED emergency department database ($N = 105,784$; 0.45\% prevalence) and the multi-center eICU Collaborative Research Database ($N = 139,282$; 2.97\% prevalence). The ensemble consists of a CatBoost classifier operating on physiological features and engineered clinical ratios; a TriageCLIP-based semantic expert that aligns GatorTron-derived triage-note embeddings with physiological representations via a Tabular ResNet before classification using LightGBM; and a velocity-aware GRU-D network modeling irregular temporal trajectories of vital signs. Experts were combined via derivative-free Nelder-Mead simplex optimization ($w_1 = 0.308, w_2 = 0.343, w_3 = 0.349$) and calibrated via PAVA isotonic regression on the Train-Meta split.

\textbf{Findings:} On blind MIMIC-IV internal validation, the SEER Master Blend outperformed every individual expert, achieving an AUROC of 0.909 and an AUPRC of 0.263 (15.1$\times$ precision lift over the 1.74\% baseline; calibrated Brier score 0.0146), compared to standalone CatBoost (0.908 AUROC, 0.259 AUPRC), GRU-D (0.905 AUROC, 0.250 AUPRC), and TriageCLIP (0.899 AUROC, 0.217 AUPRC). On external ED validation (Stanford MC-MED), SEER achieved the highest discrimination with an AUROC of 0.697 and an AUPRC of 0.010 (2.2$\times$ lift; Brier score 0.0045), outperforming NEWS2 (0.628 AUROC), SIRS (0.589 AUROC), and qSOFA (0.548 AUROC). On external ICU validation (eICU-CRD), SEER reached 0.700 AUROC and 0.071 AUPRC (2.4$\times$ lift), driven by the velocity-aware GRU-D specialist (0.697 AUROC, 0.073 AUPRC) and outperforming all clinical baselines.

\textbf{Interpretation:} Overall, our experiments across three large datasets ($N = 657,324$ total encounters) indicate that the proposed tri-modal framework provides honest, leak-free early risk stratification within 30 minutes of arrival while requiring no laboratory measurements.
\end{abstract}

\section{Introduction}

Sepsis is a life-threatening organ dysfunction due to the dysregulated host response to an infection.\cite{singer2016sepsis3} According to a systematic analysis for the Global Burden of Disease Study 2021, published in The Lancet Global Health (Gray et al., 2025), there were an estimated 166 million sepsis cases and 21.4 million all-cause sepsis-related deaths globally in 2021, accounting for 31.5\% of total global deaths.\cite{gray2025gbdsepsis}

The emergency department (ED) is the initial contact point with over 70 percent of patients already having sepsis when they enter ED \cite{perman2012initial,wang2007national}. In this setting, clinicians must quickly distinguish sepsis from a broad range of infectious and non-infectious conditions, such as fever, tachycardia, and altered mental status that resemble sepsis signs. Diabetic Ketoacidosis, inborn errors of metabolism, Kawasaki disease, and macrophage activation syndrome can all mimic the early clinical picture of sepsis, making accurate triage challenging \cite{soans2019sepsismimics,savage2011dka,long2017sepsismimics}. Current clinical screening tools like the quick Sequential Organ Failure Assessment (qSOFA), the Modified Early Warning Score (MEWS), and the Systemic Inflammatory Response Syndrome (SIRS) criteria showed limited discrimination in ED \cite{jiang2025sepsisml}. Furthermore, laboratory tests including lactate, blood cultures, and creatinine require $\sim$60 minutes for results and, in resource-limited settings, may not be available at all \cite{ismail2015lactate,jayaprakash2024state}. This creates a limited window for diagnosis and action, which increases mortality with each passing hour. A screening tool capable of outputting an accurate future probability of sepsis, using only chief complaints and the vital signs routinely collected within the first 30 minutes of arrival to any clinical environment, would address a significant unmet clinical need, enabling early intervention before organ dysfunction occurs.

Despite widespread use of traditional models, they fail to perform in early detection and prediction. The quick Sequential Organ Failure Assessment (qSOFA), which evaluates altered mental status, respiratory rate, and systolic blood pressure, was designed for bedside use without laboratory tests but has shown poor sensitivity in the ED setting, with an external validation AUROC of 0.579 on the MIMIC-IV-ED cohort. The Modified Early Warning Score (MEWS), a composite of heart rate, systolic blood pressure, respiratory rate, temperature, and level of consciousness, performed slightly better with an AUROC of 0.600 in the same cohort \cite{jiang2025sepsisml}. The Systemic Inflammatory Response Syndrome (SIRS) criteria, though more sensitive, achieved an AUROC of 0.704 and carries a high false-positive rate. SIRS also can be triggered by numerous non-infectious conditions including trauma, surgery, and pancreatitis \cite{jiang2025sepsisml,kaukonen2015sirs}. A recent study worth noting is qSepsis, which uses logistic regression on static ED features. The study reported an AUROC of 0.766 (95\% CI 0.758--0.774) on an undisclosed Chinese dataset, a notable improvement over clinical scores without laboratory results, yet still leaving substantial room for enhanced discrimination \cite{jiang2025sepsisml}. These performance gaps indicate the need for models that can extract richer predictive signals, particularly from engineered physiological ratios and the temporal dynamics of vital signs, rather than relying solely on simple static thresholds in low-resource settings.

The application of deep learning to clinical time-series data has accelerated substantially over the past decade. Early work demonstrated that recurrent neural networks, particularly Long Short-Term Memory (LSTM) architectures, could effectively model irregularly sampled physiological signals in intensive care. Zhang et al.\ trained an interpretable LSTM model on electronic health records from over 100,000 ED patients, predicting sepsis onset 4 hours before clinical diagnosis with an average AUROC of 0.89 \cite{zhang2020interpretable}. Tang et al.\ advanced this direction by combining CNN-Transformer and LSTM-Transformer architectures, incorporating both laboratory values and ICU vital signs to achieve an F1 score of 0.959, proposing a framework for hospital system integration \cite{tang2024timeseries}. Furthermore, Zhou et al.\ addressed class imbalance in clinical sepsis prediction, demonstrating improved real-world performance with machine learning models tailored to skewed event rates \cite{zhou2024sepsisml}. 

Despite these advances, several limitations prevent the use of existing ML-based sepsis models in ED and low-resource clinical settings. First, the majority of high-performing models rely on laboratory measurements (including lactate, procalcitonin, white blood cell count, albumin, and creatinine) which are not available at the point of initial ED triage and introduce delays that make early prediction extremely difficult \cite{tang2024timeseries,shashikumar2021composer}. Second, models trained exclusively on ICU data represent a population that has already been recognized as critically ill and moved directly to treatment; by this stage, the window for early intervention has largely closed and clinical teams have typically already suspected sepsis based on conventional scoring tools \cite{nemati2018interpretable,reyna2020physionet}. Third, most published approaches rely on either raw static features or hand-crafted aggregates that miss subtle compensatory interactions and short-term velocity changes hidden in vital signs \cite{jiang2025sepsisml}. Finally, few existing models provide both explainability and a deployment-ready framework, limiting their practical utility in real-world clinical environments where interpretability and ease of integration are essential for adoption \cite{wong2021epic,adams2022trews}. These gaps motivate the development of a model that (1) uses only routinely collected vital signs and unstructured triage notes, (2) explicitly models physiological ratios and temporal trajectories, (3) preserves the extreme class imbalance of real-world ED populations without suffering from mode collapse, and (4) validates successfully across external multi-center cohorts \cite{horng2017triage,goh2021unstructured}.

In this study, we develop and validate a Tri-Modal Meta-Ensemble (SEER) for early sepsis prediction within 30 minutes of emergency department arrival that addresses each of these limitations. Rather than relying on a single model susceptible to decreased performance in heavily imbalanced real-world datasets (1.76\% sepsis prevalence), our architecture distributes the prediction task across three specialized domain experts. Expert 1 uses a CatBoost gradient-boosting classifier on engineered physiological ratios. Expert 2 extracts semantic contextual embeddings from triage chief complaints using a frozen GatorTron (345M) clinical language model (with a Tabular ResNet cross-modal projection when text is absent), fusing them with vital signs via LightGBM. Expert 3 processes continuous vital-sign sequences utilizing a velocity-aware Gated Recurrent Unit with Decay (GRU-D) to capture the rate of clinical deterioration within rapid 30-minute triage windows. These experts are dynamically weighted on a dedicated hold-out stacking split using derivative-free Nelder-Mead simplex optimization to strictly maximize the Area Under the Precision-Recall Curve (AUPRC). Furthermore, we externally validate our framework across 105,784 emergency department encounters from Stanford MC-MED and 139,282 intensive care encounters from the multi-center eICU Collaborative Research Database.

\section{Methods}

\subsection{Data Sources \& Ethical Standards}
To train and internally validate the ensemble's parameters, MIMIC-IV was used \cite{johnson2023mimiciv,johnson2023mimicived}. MIMIC-IV (Medical Information Mart for Intensive Care IV) was created by researchers at the MIT Laboratory for Computational Physiology (LCP) in collaboration with Beth Israel Deaconess Medical Center (BIDMC). It is a large, de-identified electronic health record database designed specifically for computational clinical research \cite{goldberger2000physionet}, containing comprehensive emergency department triage records (`MIMIC-IV-ED`) linked to inpatient microbiology, medication, and diagnostic records.

In order to ensure a truly unbiased and clinically relevant validation across care settings, two independent external datasets were used. First, we incorporated the MC-MED (Multimodal Clinical Monitoring in the Emergency Department) dataset, derived from adult emergency department visits at Stanford Health Care between 2020 and 2022 \cite{kansal2025mcmed,physionet_mcmed}. It provides continuously monitored vital signs, triage chief complaints, and structured clinical orders. Second, we evaluated the eICU Collaborative Research Database (eICU-CRD), a multi-center intensive care database created by Philips Healthcare in collaboration with MIT LCP encompassing over 200,000 admissions across 208 United States hospitals \cite{pollard2018eicu}.

Since these three datasets contain de-identified patients and the data is anonymized, the requirement for individual patient consent was waived. Access was granted after completing the required CITI (Collaborative Institutional Training Initiative) certification {(author S.B., certification ORCID 0000-0002-3542-7552).}

\subsection{Cohort Characteristics}
As depicted in Table \ref{tab:cohorts}, all three cohorts preserve natural real-world class imbalance across distinct clinical settings. In the MIMIC-IV emergency department cohort ($N = 412,258$), incident sepsis occurs in 1.76\% of encounters (roughly 1 in 57 patients). The external Stanford MC-MED cohort exhibits an even lower prevalence of 0.45\% (1 in 222 encounters), raising substantial challenges for cross-hospital generalization, whereas the multi-center eICU-CRD cohort exhibits a 2.97\% prevalence (1 in 34 encounters) under intensive care domain shift.

\begin{table}[htbp]
\centering
\caption{Cohort Demographics and Sepsis Prevalence Across Internal and External Datasets}
\label{tab:cohorts}
\resizebox{\textwidth}{!}{%
\begin{tabular}{llccc}
\toprule
\textbf{Cohort} & \textbf{Clinical Setting} & \textbf{Total Encounters ($N$)} & \textbf{Sepsis Positive} & \textbf{Sepsis Prevalence} \\
\midrule
\textbf{MIMIC-IV} (Train-Base Split, 68\%) & Emergency Dept (First 30m) & 280,898 & 4,944 & 1.76\% \\
\textbf{MIMIC-IV} (Train-Meta Split, 12\%) & Emergency Dept (Stacking/PAVA) & 49,570 & 873 & 1.76\% \\
\textbf{MIMIC-IV} (Blind Internal Val, 20\%) & Emergency Dept (First 30m) & 81,790 & 1,422 & 1.74\% \\
\textbf{Stanford MC-MED} (External 1) & Emergency Dept (First 30m) & 105,784 & 472 & 0.45\% \\
\textbf{eICU-CRD} (External 2) & Intensive Care Unit (First 30m) & 139,282 & 4,135 & 2.97\% \\
\bottomrule
\end{tabular}%
}
\end{table}

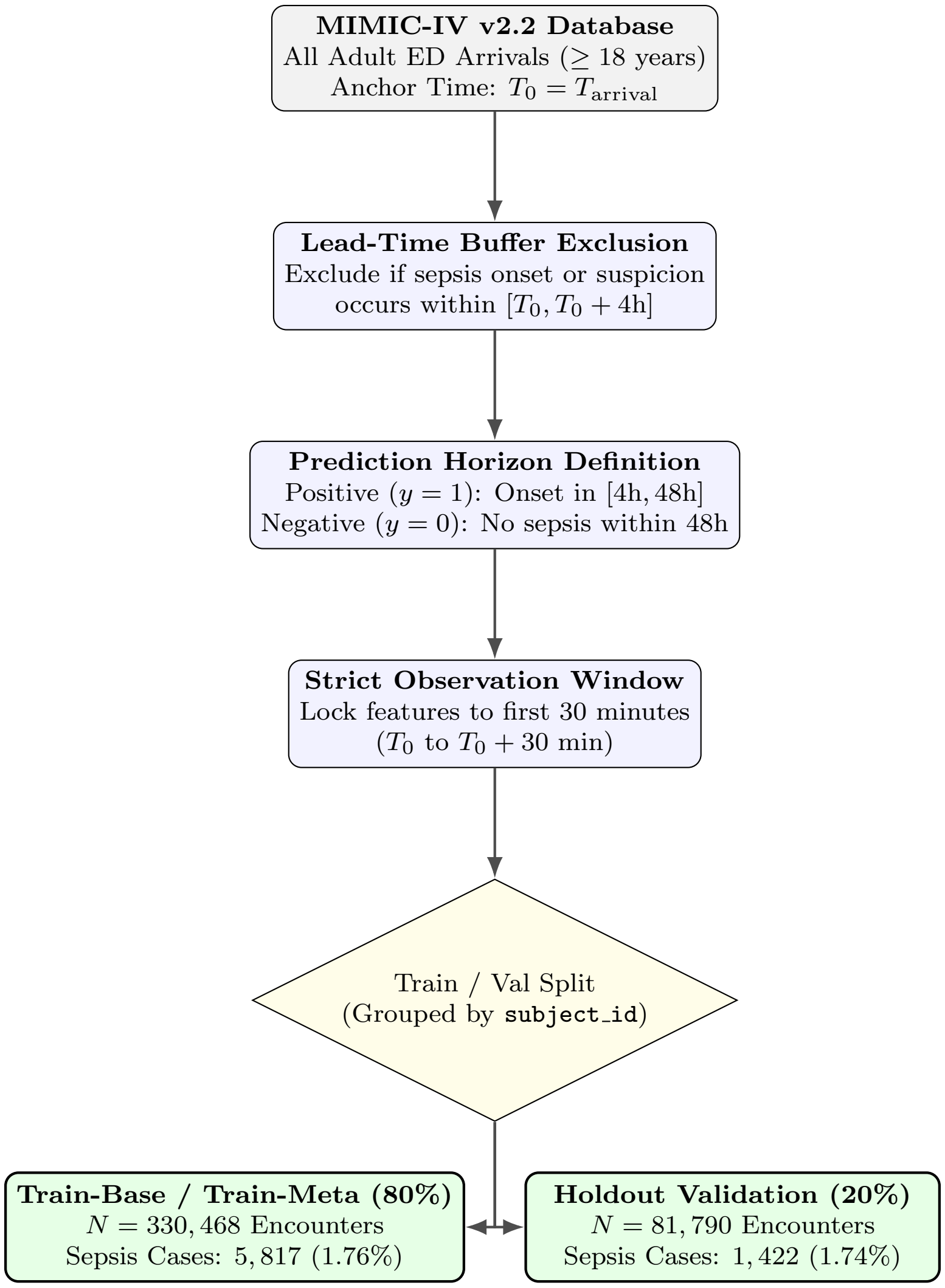
\begin{figure}[H]
\centering
\begin{tikzpicture}[
    node distance=1.5cm and 2cm,
    every node/.style={font=\footnotesize},
    box/.style={draw, rounded corners, minimum width=4cm, minimum height=1cm, align=center, fill=blue!5},
    decision/.style={diamond, draw, aspect=2, minimum width=3.5cm, align=center, fill=yellow!10},
    result/.style={draw, rounded corners, minimum width=4.5cm, minimum height=1cm, align=center, fill=green!10, thick},
    arrow/.style={-Latex, thick, draw=black!70}
]

\node[box, fill=gray!10] (mimic) {\textbf{MIMIC-IV v2.2 Database}\\All Adult ED Arrivals ($\ge 18$ years)\\Anchor Time: $T_0 = T_{\text{arrival}}$};

\node[box, below=1.2cm of mimic] (filter) {\textbf{Lead-Time Buffer Exclusion}\\Exclude if sepsis onset or suspicion\\occurs within $[T_0, T_0 + 4\text{h}]$};

\node[box, below=1.2cm of filter] (horizon) {\textbf{Prediction Horizon Definition}\\Positive ($y=1$): Onset in $[4\text{h}, 48\text{h}]$\\Negative ($y=0$): No sepsis within 48h};

\node[box, below=1.2cm of horizon] (obs) {\textbf{Strict Observation Window}\\Lock features to first 30 minutes\\($T_0$ to $T_0 + 30\text{ min}$)};

\node[decision, below=1.2cm of obs] (split) {Train / Val Split\\(Grouped by \texttt{subject\_id})};

\node[result, below left=1.2cm and -1cm of split] (train) {\textbf{Train-Base / Train-Meta (80\%)}\\$N = 330,468$ Encounters\\Sepsis Cases: $5,817$ ($1.76\%$)};

\node[result, below right=1.2cm and -1cm of split] (val) {\textbf{Holdout Validation (20\%)}\\$N = 81,790$ Encounters\\Sepsis Cases: $1,422$ ($1.74\%$)};

\draw[arrow] (mimic) -- (filter);
\draw[arrow] (filter) -- (horizon);
\draw[arrow] (horizon) -- (obs);
\draw[arrow] (obs) -- (split);
\draw[arrow] (split.south) |- (train.east);
\draw[arrow] (split.south) |- (val.west);

\end{tikzpicture}
\caption{\textbf{Roadmap for curating the leakage-free, imbalanced Sepsis-3 triage cohort.} To ensure clinical transportability and prevent target leakage, the primary cohort was restricted entirely to adult Emergency Department (ED) presentations from MIMIC-IV. Patients who met Sepsis-3 criteria or were initiated on a sepsis workup (cultures/antibiotics) within the first 4 hours of arrival were excluded. This strict 4-hour lead-time buffer guarantees the model acts as a true early-warning screening tool rather than detecting overt, already-treated shock. Positive cases were defined as patients developing Sepsis-3 between 4 and 48 hours post-arrival. For the remaining cohort, the observation window was strictly locked to the first 30 minutes of arrival ($T_0$ to $T_0 + 30$\,min) to simulate an initial triage encounter. The final cleaned dataset ($N=412,258$) was split 80/20 at the patient level (\texttt{subject\_id}), preserving a highly imbalanced, real-world prevalence of 1.74\%--1.76\%.}
\label{fig:cohort_roadmap}
\end{figure}

The primary objective of this study was to identify patients at risk of developing sepsis before clinical deterioration occurs, using only non-invasive bedside information collected within the first 30 minutes of arrival ($T_0$ to $T_0 + 30\text{ minutes}$). Doing so required careful cohort curation from the MIMIC-IV database to prevent target and temporal alignment leakage. Following Sepsis-3 consensus logic, the timestamp of clinician suspicion ($T_{\text{suspicion}}$) was defined by the co-occurrence of microbiological cultures and qualifying systemic antibiotic orders ($T_{\text{suspicion}} = \min(T_{\text{culture}}, T_{\text{antibiotic}})$), confirmed by hospital sepsis diagnosis. Because many patients presenting to the ED are already suspected of having sepsis or present in overt septic shock upon arrival, we excluded any encounter where clinician suspicion or sepsis onset occurred within the first 4 hours of arrival ($< T_0 + 4\text{ hours}$). Positive incident cases ($y = 1$) were restricted to patients with sepsis onset between 4 and 48 hours after arrival ($[4\text{h}, 48\text{h}]$, yielding a median early warning lead time of 9.4 hours). Furthermore, whereas many prior studies artificially balance their training cohorts by downsampling non-septic patients, we preserved the natural 1.74\%--1.76\% class distribution. To prevent any validation leakage during ensemble weight optimization and probability calibration, the 80\% development split ($N = 330,468$) was partitioned into a Train-Base split (85\%, $N = 280,898$) for training the three base experts and a disjoint Train-Meta split (15\%, $N = 49,570$) for fitting the Nelder-Mead meta-learner and PAVA isotonic calibrator, keeping the 20\% internal validation cohort ($N = 81,790$) completely blind. The complete cohort curation pipeline is illustrated in Figure \ref{fig:cohort_roadmap}.

\subsection{Feature Engineering Across Three Modalities}
Since the major goal of this paper was to avoid any sort of data leakage while doing its best to approximate real-world scenarios, features that could independently allow a human doctor to make a definite prediction (e.g., delayed lactate test results) were dropped. Only the most immediate, early-acquired features were kept, including heart rate, systolic blood pressure (SBP), diastolic blood pressure (DBP), mean arterial pressure (MAP), respiratory rate, oxygen saturation (SpO$_2$), and body temperature. To capture the complex physiological and semantic presentation of sepsis from this bedside data, we engineered three distinct data representations:
\begin{enumerate}

    \item \textbf{Structured Physiological Features:} Beyond standard statistical aggregations (minimum, maximum, mean, standard deviation), we engineered clinically derived features including Shock Index ($\text{HR} / \text{SBP}$), Modified Shock Index ($\text{HR} / \text{MAP}$), and Pulse Pressure ($\text{SBP} - \text{DBP}$). Furthermore, to capture age-related physiological decay and respiratory decompensation, we added clinical super-features such as the Age-Adjusted Shock Index ($\text{SI}_{\max} \times \text{Age}$), Cardiopulmonary Collapse Index ($\text{HR}_{\max} \times \text{RR}_{\max}$), and Respiratory Strain Index ($\text{RR}_{\max} / \text{SpO}_{2,\min}$).
    
    \item \textbf{Unstructured Clinical Semantics:} We extracted the chief complaints from the ED triage notes to serve as the unstructured text modality, which captures the patient's presenting symptoms in a brief phrase \cite{chang2020bert}. To process and normalize these notes, we utilized a frozen GatorTron-base (345M parameters) clinical language model \cite{yang2022gatortron} to extract contextual hidden-state embeddings, which are subsequently projected into a 256-dimensional aligned semantic space.
    
    \item \textbf{Continuous Temporal Time-Series Sequences:} For the third expert, we constructed uniform 3D tensors ($\mathbf{X} \in \mathbb{R}^{N \times T \times D}$, with $T = 8$ maximum time steps) to capture short-term vital-sign fluctuations while handling irregular sampling. Because data was strictly restricted to the 30-minute triage window, temporal sequences were exceptionally brief. Across the cohort, patients had a median of 1 to 2 sequential vital-sign checks. For a patient $i$ with $L_i$ actual measurements, recorded values were right-padded with zeros when $L_i < T$:
\begin{equation}
\mathbf{X}_{i, t, d} = 
\begin{cases} 
v_{t, d}, & \text{if } t \le L_i \quad (\text{Real observation}) \\ 
0, & \text{if } L_i < t \le T \quad (\text{Right-padding}) 
\end{cases}
\end{equation}
To prevent the neural network from mistaking an artificial zero for a true clinical measurement, we paired this with an observation missingness mask $\mathbf{M} \in \{0, 1\}^{N \times T \times D}$:
\begin{equation}
\mathbf{M}_{i, t, d} = 
\begin{cases} 
1, & \text{if variable } d \text{ was actively measured at step } t \\ 
0, & \text{if variable } d \text{ is missing or padded} 
\end{cases}
\end{equation}
Finally, because the time between consecutive checks is irregular in clinical practice, we accompanied these with a continuous time-delta matrix $\mathbf{\Delta} \in \mathbb{R}_{\ge 0}^{N \times T \times D}$ tracking the exact hours elapsed since the previous recorded observation ($\mathbf{\Delta}_{i, t, d} = t_{\text{current}} - t_{\text{prior}}$).
\end{enumerate}

\subsection{Model Architectures (The Tri-Modal Experts)}
Rather than relying on a single model that fails when a modality is missing, the predictive framework combines three distinct expert networks (Figure \ref{fig:moe_architecture}), each tailored to a specific clinical data regime:

\paragraph{Expert 1 (Tabular Physiology Specialist):} Expert 1 is a CatBoost classifier \cite{prokhorenkova2018catboost}, a gradient-boosting decision tree algorithm that builds symmetric trees sequentially \cite{grinsztajn2022tree}. Symmetric trees provide strong inductive biases for sparse, noisy tabular EHR data and handle missing values natively. Class weighting (\texttt{scale\_pos\_weight} $= \sqrt{N_{-}/N_{+}} \approx 7.5$) was applied on the Train-Base split to penalize false negatives under the 1.76\% training prevalence.

\paragraph{Expert 2 (Phenotype-Aware TriageCLIP):} Expert 2 is a cross-modal architecture designed to incorporate unstructured triage notes and provide semantic resilience when vital signs are sparse or appear normal. During training, triage chief complaints were passed through the frozen GatorTron-base (345M) language model \cite{yang2022gatortron} and projected into a 256-dimensional semantic space. In parallel, a Tabular ResNet encoder (mapping standardized physiological features through two 256-unit residual blocks) was trained using a hybrid cosine-contrastive alignment objective \cite{khosla2020supcon} to project continuous vital signs into the aligned 256-dimensional GatorTron semantic latent space. These 256 semantic features are concatenated with the engineered physiological features to train a LightGBM classifier \cite{ke2017lightgbm}. When triage text is available (MIMIC-IV and Stanford MC-MED), Expert 2 leverages the direct GatorTron text representations alongside vital signs; when unstructured triage text is absent at external ICU sites (eICU-CRD), the Tabular ResNet projects the vital signs into the 256-dimensional semantic space for zero-shot cross-modal inference.

\paragraph{Expert 3 (Temporal Dynamics Specialist):} Expert 3 is a padding-safe, velocity-aware Gated Recurrent Unit with Decay (GRU-D), adapted from Che et al.\ \cite{che2018grud} for rapid triage sequences with missing values. In clinical practice, vital signs are not recorded at fixed intervals; to account for this, GRU-D uses the missingness mask $\mathbf{M}_t$, step-to-step physiological velocity ($\Delta\mathbf{x}_t = \mathbf{x}_t - \mathbf{x}_{\text{last}}$), and a trainable temporal decay factor $\gamma_t$:
\begin{equation}
    \gamma_t = \exp\big\{-\max(0, \mathbf{W}_\gamma \Delta t)\big\}
\end{equation}
Here, $\Delta t$ is the time elapsed since a variable was last measured, and $\mathbf{W}_\gamma$ is learned during training. When a measurement is recent ($\Delta t \approx 0$), $\gamma_t = 1$, preserving the last observed vital sign ($\mathbf{x}_{\text{last}}$). Crucially, to prevent artificial signal decay across right-padded steps when $L_i < T$, the recurrent hidden state update is masked to freeze strictly at each patient's final valid measurement step $L_i$ and fused with the encoded baseline physiological context.

\subsection{Stacking Optimization (The Meta-Learner)}
To combine the three experts under severe class imbalance (1.76\% prevalence) without validation leakage, we used a late-fusion (probability stacking) meta-ensemble fitted strictly on the held-out Train-Meta split ($N = 49,570$). Optimizing AUROC alone on skewed clinical cohorts is hazardous because it rewards true negatives and leads to excessive false alarms \cite{davis2006relationship}. Instead, we directly maximized the Area Under the Precision-Recall Curve (AUPRC) on out-of-sample Train-Meta predictions using derivative-free Nelder-Mead simplex optimization \cite{nelder1965simplex} subject to $\sum_{m=1}^3 w_m = 1, w_m \ge 0$:
\begin{equation}
P_{\text{Final}} = w_1 P_{\text{CatBoost}} + w_2 P_{\text{TriageCLIP}} + w_3 P_{\text{GRU-D}}
\label{eq:stacking}
\end{equation}
\begin{equation}
    \mathbf{w}^* = \arg\max_{\mathbf{w}} \left[ \text{AUPRC}\left(\mathbf{y}_{\text{meta}}, \sum_{m=1}^3 w_m \mathbf{p}_{m,\text{meta}}\right) \right] \quad \text{s.t.} \quad \sum_{m=1}^3 w_m = 1, \; w_m \ge 0
\end{equation}
Nelder-Mead optimization converged to balanced weights across all three modalities ($w_1 = 0.308, w_2 = 0.343, w_3 = 0.349$), which were frozen prior to evaluating the blind internal validation ($N = 81,790$) and external cohorts.

\subsection{Statistical Evaluation \& Clinical Calibration}
In order to give a clear, robust picture of our final model’s clinical relevance, the AUROC, AUPRC, and Brier Score metrics were calculated.

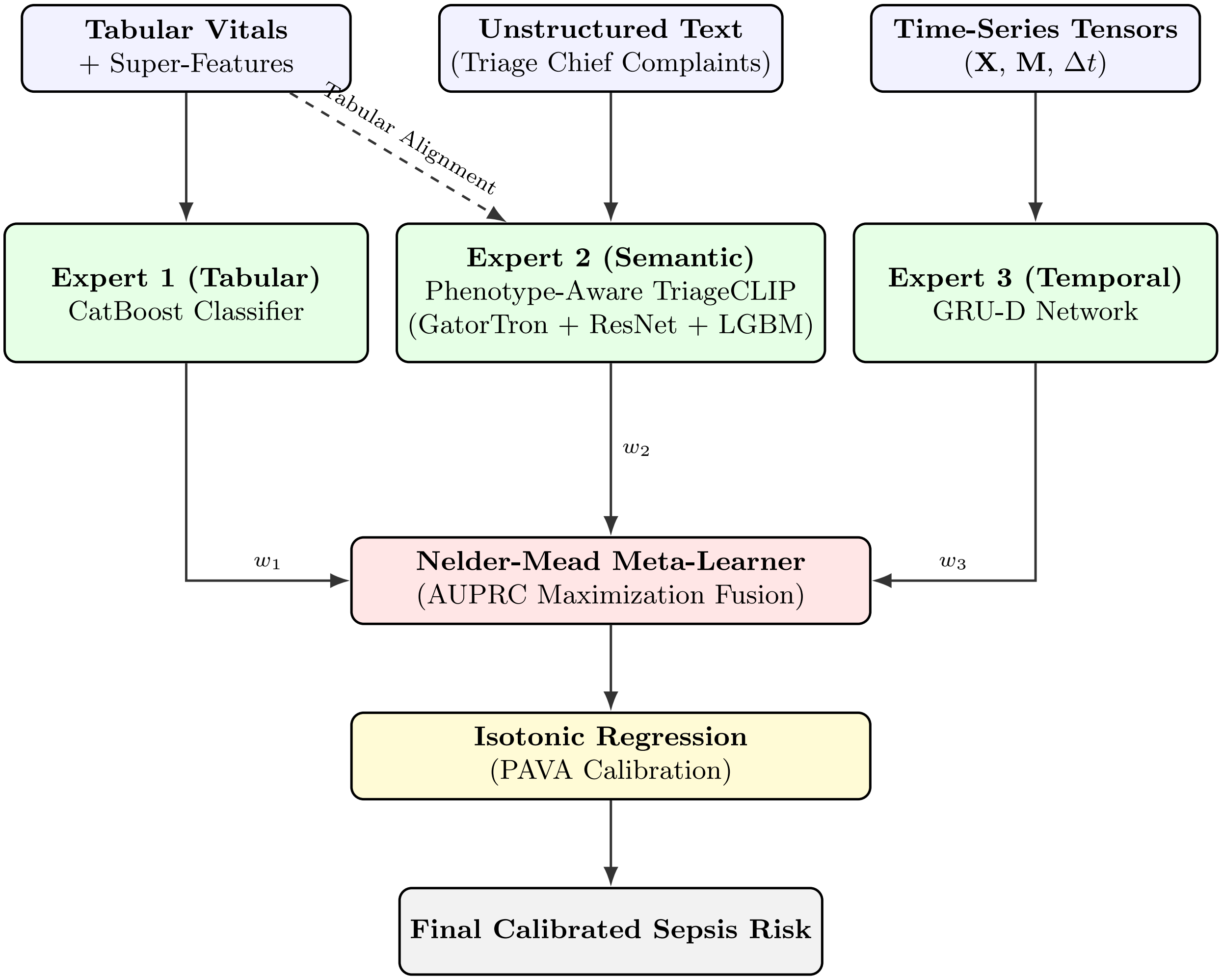
\begin{figure}[H]
\centering
\resizebox{\textwidth}{!}{%
\begin{tikzpicture}[
    node distance=1.5cm and 0.8cm,
    every node/.style={font=\small},
    input/.style={draw, rounded corners, minimum width=3.8cm, minimum height=1cm, align=center, fill=blue!5, thick},
    expert/.style={draw, rounded corners, minimum width=4.2cm, minimum height=1.6cm, align=center, fill=green!10, thick},
    fusion/.style={draw, rounded corners, minimum width=6cm, minimum height=1cm, align=center, fill=red!10, thick},
    calib/.style={draw, rounded corners, minimum width=6cm, minimum height=1cm, align=center, fill=yellow!20, thick},
    output/.style={draw, rounded corners, minimum width=4cm, minimum height=1cm, align=center, fill=gray!10, thick},
    arrow/.style={-Latex, thick, draw=black!80}
]

\node[input] (vitals) {\textbf{Tabular Vitals}\\+ Super-Features};
\node[input, right=1cm of vitals] (text) {\textbf{Unstructured Text}\\(Triage Chief Complaints)};
\node[input, right=1cm of text] (seq) {\textbf{Time-Series Tensors}\\($\mathbf{X}$, $\mathbf{M}$, $\Delta t$)};

\node[expert, below=1.5cm of vitals] (exp1) {\textbf{Expert 1 (Tabular)}\\CatBoost Classifier};
\node[expert, below=1.5cm of text] (exp2) {\textbf{Expert 2 (Semantic)}\\Phenotype-Aware TriageCLIP\\(GatorTron + ResNet + LGBM)};
\node[expert, below=1.5cm of seq] (exp3) {\textbf{Expert 3 (Temporal)}\\GRU-D Network};

\node[fusion, below=2cm of exp2] (meta) {\textbf{Nelder-Mead Meta-Learner}\\(AUPRC Maximization Fusion)};

\node[calib, below=1cm of meta] (isotonic) {\textbf{Isotonic Regression}\\(PAVA Calibration)};

\node[output, below=1cm of isotonic] (out) {\textbf{Final Calibrated Sepsis Risk}};

\draw[arrow] (vitals) -- (exp1);
\draw[arrow] (text) -- (exp2);
\draw[arrow] (seq) -- (exp3);

\draw[arrow, dashed] ([xshift=1.2cm]vitals.south) -- ([xshift=-1.2cm]exp2.north) node[midway, above, sloped, font=\scriptsize] {Tabular Alignment};

\draw[arrow] (exp1.south) |- (meta.west) node[pos=0.75, above, font=\scriptsize] {$w_1$};
\draw[arrow] (exp2.south) -- (meta.north) node[pos=0.5, right, font=\scriptsize] {$w_2$};
\draw[arrow] (exp3.south) |- (meta.east) node[pos=0.75, above, font=\scriptsize] {$w_3$};

\draw[arrow] (meta) -- (isotonic);
\draw[arrow] (isotonic) -- (out);

\end{tikzpicture}
}
\caption{Architecture of the Tri-Modal Meta-Ensemble. The system processes structured physiological vitals, unstructured triage text, and continuous temporal trajectories through three dedicated experts (CatBoost, Phenotype-Aware TriageCLIP, and GRU-D). The individual probability outputs are optimally fused using a Nelder-Mead meta-learner to maximize AUPRC via learned weights ($w_1, w_2, w_3$), followed by Isotonic Regression to output a clinically calibrated sepsis risk.}
\label{fig:moe_architecture}
\end{figure}

A serious need for calibration was present due to the severe class imbalance during training, where we applied \texttt{scale\_pos\_weight} parameters to intentionally inflate minority probabilities so the algorithms wouldn't ignore sepsis. We then applied Isotonic Regression via the Pool Adjacent Violators Algorithm (PAVA), fitted on the Train-Meta split, to calibrate those raw output scores to true empirical prevalence \cite{zadrozny2002transforming}. The complete end-to-end architecture—illustrating how structured vitals, unstructured triage text, and irregular time-series tensors flow through the three respective experts, combine via the Nelder-Mead meta-learner ($w_1, w_2, w_3$), and pass through PAVA isotonic calibration to produce the final sepsis risk score—is shown in Figure \ref{fig:moe_architecture}.

To evaluate the accuracy of the model's predicted risk probabilities, we calculated the Brier Score \cite{brier1950verification}, which measures the mean squared error between the predicted probability $p_i \in [0, 1]$ and the actual binary clinical outcome $y_i \in \{0, 1\}$ across all $N$ patients:
\begin{equation}
    \text{Brier Score} = \frac{1}{N} \sum_{i=1}^{N} (p_i - y_i)^2
\end{equation}

Lastly, to ensure real-world clinical utility, Vickers' Decision Curve Analysis (DCA) was employed \cite{vickers2006dca,vickers2019guide}. Unlike standard discrimination metrics, DCA specifically models the trade-off costs of false positives versus false negatives using the mathematical framework of Net Benefit across various risk thresholds $p_t$:
\begin{equation}
    NB(p_t) = \frac{TP}{N} - \frac{FP}{N} \left( \frac{p_t}{1 - p_t} \right)
\end{equation}

\section{Results}
To thoroughly evaluate the proposed framework, we conducted a six-stage experimental assessment. First, we evaluated all models and bedside rules strictly on the first 30 minutes of clinical arrival data using the blind held-out MIMIC-IV cohort ($N = 81,790$). Second, to demonstrate why a multi-expert architecture is necessary, we evaluated each expert across challenging clinical sub-cohorts (cryptic sepsis presentations with normal initial vitals and sparse single-snapshot triage vitals). Third, we tested out-of-distribution generalization on two massive external cohorts: 105,784 emergency department visits from Stanford MC-MED and 139,282 intensive care encounters from eICU-CRD. Fourth, we compared SEER against published state-of-the-art sepsis models. Fifth, we evaluated probability calibration via the Brier score. Finally, we quantified real-world operational impact across four clinical sensitivity tiers and Decision Curve Analysis (DCA).

\subsection{Internal Validation \& Expert Comparison}
To evaluate model performance strictly within the initial clinical observation window, all models and bedside 
scoring rules were evaluated on the blind held-out MIMIC-IV cohort ($N = 81,790$) using exclusively vital signs 
recorded within the first 30 minutes of arrival alongside the initial triage chief complaint.

As shown in the top panel of Table \ref{tab:performance}, traditional clinical bedside scoring rules calculated 
from 30-minute vitals demonstrated limited precision under realistic class imbalance (qSOFA AUROC 0.683, AUPRC 
0.101; SIRS AUROC 0.755, AUPRC 0.098; NEWS2/MEWS AUROC 0.835, AUPRC 0.155). Among our specialized experts, the 
tabular CatBoost specialist operating strictly on 30-minute engineered vitals achieved an AUROC of 0.908 and an 
AUPRC of 0.259. Incorporating unstructured triage text via the GatorTron and Tabular ResNet TriageCLIP expert 
achieved an AUROC of 0.899 and an AUPRC of 0.217, while the padding-safe, velocity-aware GRU-D network reached 
an AUROC of 0.905 and an AUPRC of 0.250. Combining all three specialists via derivative-free Nelder-Mead 
optimization on the held-out Train-Meta split yielded balanced ensemble weights ($w_1 = 0.308$ for CatBoost, 
$w_2 = 0.343$ for TriageCLIP, and $w_3 = 0.349$ for GRU-D). Evaluated blindly on the internal validation set, 
the SEER Master Blend outperformed every individual expert, achieving an AUROC of 0.909 and an AUPRC of 0.263, 
providing a 15.1-fold precision lift over the 1.74\% baseline prevalence (calibrated Brier score 0.0146) without 
requiring any laboratory measurements.

\begin{table}[htbp]
\centering
\caption{Discriminative Performance (AUROC and AUPRC) Across Internal (MIMIC-IV, First 30 Minutes) and Dual External (Stanford MC-MED and eICU-CRD) Validation Cohorts}
\label{tab:performance}
\resizebox{\textwidth}{!}{%
\begin{tabular}{llcc}
\toprule
\textbf{Cohort / Model} & \textbf{Modality} & \textbf{AUROC} & \textbf{AUPRC} \\
\midrule
\multicolumn{4}{c}{\textbf{MIMIC-IV (Blind Internal Validation, First 30 Minutes, $N = 81,790$, Prev. = 1.74\%)}} \\
\midrule
\textbf{qSOFA (Clinical Rule)} & 30-Min Vitals (RR, SBP) & 0.683 & 0.101 \\
\textbf{SIRS (Lab-Free Rule)} & 30-Min Vitals (HR, RR, Temp) & 0.755 & 0.098 \\
\textbf{Shock Index (HR/SBP)} & 30-Min Vitals Ratio & 0.788 & 0.105 \\
\textbf{NEWS2 / MEWS Composite} & 30-Min Bedside Rule (5 Vitals) & 0.835 & 0.155 \\
\textbf{TriageCLIP (Expert 2)} & GatorTron Text + Tabular ResNet & 0.899 & 0.217 \\
\textbf{GRU-D (Expert 3)} & 30-Min Velocity-Aware Trajectories & 0.905 & 0.250 \\
\textbf{CatBoost (Expert 1)} & 30-Min Engineered Vitals & 0.908 & 0.259 \\
\textbf{SEER (Master Blend)} & \textbf{All Modalities (First 30 Minutes)} & \textbf{0.909} & \textbf{0.263} \\
\midrule
\multicolumn{4}{c}{\textbf{Stanford MC-MED (External ED Validation, $N = 105,784$, Prev. = 0.45\%)}} \\
\midrule
\textbf{qSOFA (Clinical Rule)} & Bedside Rule (RR, SBP) & 0.548 & 0.005 \\
\textbf{SIRS (Lab-Free Rule)} & Bedside Rule (HR, RR, Temp) & 0.589 & 0.006 \\
\textbf{Shock Index (HR/SBP)} & Physiological Ratio & 0.619 & 0.007 \\
\textbf{NEWS2 / MEWS Composite} & Bedside Rule (5 Vitals) & 0.628 & 0.007 \\
\textbf{TriageCLIP (Expert 2)} & GatorTron Text + Tabular ResNet & 0.680 & 0.009 \\
\textbf{CatBoost (Expert 1)} & Engineered Tabular Vitals & 0.694 & 0.010 \\
\textbf{GRU-D (Expert 3)} & 30-Min Velocity-Aware Trajectories & 0.695 & 0.009 \\
\textbf{SEER (External Ensemble)} & \textbf{Multi-Modal Ensemble} & \textbf{0.697} & \textbf{0.010} \\
\midrule
\multicolumn{4}{c}{\textbf{eICU-CRD (External ICU Validation, $N = 139,282$, Prev. = 2.97\%)}} \\
\midrule
\textbf{SIRS (Lab-Free Rule)} & Bedside Rule (HR, RR, Temp) & 0.654 & 0.054 \\
\textbf{qSOFA (Clinical Rule)} & Bedside Rule (RR, SBP) & 0.678 & 0.063 \\
\textbf{CatBoost (Expert 1)} & Engineered Tabular Vitals & 0.681 & 0.065 \\
\textbf{TriageCLIP (Expert 2, Zero-Shot)} & Vitals $\rightarrow$ Tabular ResNet Semantics & 0.681 & 0.054 \\
\textbf{GRU-D (Expert 3)} & 30-Min Velocity-Aware Trajectories & 0.697 & \textbf{0.073} \\
\textbf{SEER (External Ensemble)} & \textbf{Tri-Modal Ensemble} & \textbf{0.700} & 0.071 \\
\bottomrule
\end{tabular}%
}
\end{table}

\subsection{Domain-Specific Sub-Cohort \& Modality Ablation Analysis}
SEER's multi-expert design is motivated by the need for operational versatility when specific clinical modalities 
are uninformative. Evaluated across targeted clinical regimes (Table \ref{tab:subgroup_performance}), the 
tri-modal SEER ensemble achieved the highest discrimination across every clinical scenario. In cryptic 
presentations with completely normal initial vitals ($\text{SIRS}=0, \text{qSOFA}=0$, where traditional bedside 
rules fail completely by definition), SEER reached an AUROC of 0.881, surpassing standalone CatBoost (0.877), 
GRU-D (0.875), and TriageCLIP (0.867). Similarly, on sparse single-snapshot vitals typical of a rapid 30-minute 
triage window, SEER achieved an AUROC of 0.910 and an AUPRC of 0.182, outperforming CatBoost (0.909 / 0.175), 
GRU-D (0.906 / 0.167), and TriageCLIP (0.898 / 0.157). Furthermore, in the external ICU cohort lacking triage 
notes (eICU-CRD, Table \ref{tab:performance}), the velocity-aware GRU-D specialist achieved the highest 
individual precision (0.697 AUROC, 0.073 AUPRC), driving the SEER ensemble to an overall AUROC of 0.700.

\begin{table}[H]
\centering
\caption{Clinical Sub-Cohort Evaluation on MIMIC-IV (Cryptic and Sparse Presentations)}
\label{tab:subgroup_performance}
\resizebox{\textwidth}{!}{%
\begin{tabular}{lccccc}
\toprule
\textbf{Clinical Sub-Cohort / Scenario} & \textbf{Patients ($N$)} & \textbf{CatBoost (Exp 1)} & \textbf{TriageCLIP (Exp 2)} & \textbf{GRU-D (Exp 3)} & \textbf{SEER (Ensemble)} \\
 & \textbf{(Sepsis \%)} & \textbf{AUROC / AUPRC} & \textbf{AUROC / AUPRC} & \textbf{AUROC / AUPRC} & \textbf{AUROC / AUPRC} \\
\midrule
\textbf{All ED Triage (Full Cohort)} & 81,790 (1.74\%) & 0.908 / 0.259 & 0.899 / 0.217 & 0.905 / 0.250 & \textbf{0.909 / 0.263} \\
\textbf{Cryptic Presentation} ($\text{SIRS}=0, \text{qSOFA}=0$) & 42,352 (0.47\%) & 0.877 / \textbf{0.060} & 0.867 / 0.045 & 0.875 / 0.045 & \textbf{0.881} / 0.056 \\
\textbf{Sparse / Single-Snapshot Vitals} & 33,919 (1.18\%) & 0.909 / 0.175 & 0.898 / 0.157 & 0.906 / 0.167 & \textbf{0.910 / 0.182} \\
\bottomrule
\end{tabular}%
}
\end{table}

\subsection{Dual External Generalization: Stanford MC-MED (ED) and eICU-CRD (ICU)}
To evaluate out-of-distribution generalization across distinct care settings, we tested the models on two 
independent databases: 105,784 adult emergency department visits from the Stanford MC-MED database 
(0.45\% sepsis prevalence), representing true cross-hospital ED triage validation, and 139,282 ICU encounters 
from the eICU-CRD database (2.97\% sepsis prevalence), representing extreme care-setting and medication 
domain shift. Cohort sizes and prevalences are summarized in Table \ref{tab:performance}.

On the external Stanford MC-MED emergency department cohort (Table \ref{tab:performance}, middle panel), 
traditional clinical screening tools showed poor discrimination under the strict 4-to-48-hour prediction window 
and low 0.45\% prevalence: qSOFA reached an AUROC of 0.548 (AUPRC 0.005), SIRS reached 0.589 (AUPRC 0.006), and 
the 5-vital NEWS2/MEWS composite reached 0.628 (AUPRC 0.007). In contrast, all three SEER specialists generalized 
effectively (TriageCLIP 0.680 AUROC; CatBoost 0.694 AUROC; GRU-D 0.695 AUROC), and the SEER Master Blend 
achieved the highest overall discrimination with an AUROC of 0.697 and an AUPRC of 0.010---a 2.2$\times$ 
precision lift over the 0.45\% baseline (calibrated Brier score 0.0045). Conversely, in the eICU-CRD cohort 
(Table \ref{tab:performance}, lower panel), where patients are already admitted to the ICU and receiving 
vasoactive infusions that pharmacologically mask static hypotension, the velocity-aware GRU-D branch excelled 
(AUROC 0.697, AUPRC 0.073), propelling the SEER external ensemble to an AUROC of 0.700 and an AUPRC of 0.071 
(2.4$\times$ lift; Brier score 0.0333) and outperforming both CatBoost (0.681), zero-shot Tabular ResNet 
TriageCLIP (0.681), and traditional bedside rules (SIRS 0.654; qSOFA 0.678).

\subsection{Comparison with State-of-the-Art Literature}
Table \ref{tab:sota_combined} contextualizes SEER alongside landmark sepsis prediction studies. Existing models 
generally face a trade-off between requiring delayed laboratory panels (e.g., TREWScore, COMPOSER, COMPOSER-LLM) 
or relying on static vital-sign snapshots without temporal or semantic modeling (e.g., qSepsis). SEER bridges 
these gaps by combining lab-free vital signs, unstructured triage text, and velocity-aware temporal decay while 
transparently reporting precision metrics across multiple operating thresholds under extreme class imbalance.

\begin{table*}[htbp]
\centering
\caption{Comprehensive Comparison of Architectural Features and Reported Performance Across State-of-the-Art Sepsis Models}
\label{tab:sota_combined}
\resizebox{\textwidth}{!}{%
\begin{tabular}{llcccccc}
\toprule
\textbf{Model / Study (Year)} & \textbf{Core Architecture} & \textbf{Lab-Free} & \textbf{Time-Series} & \textbf{NLP / Text} & \textbf{External Val?} & \textbf{Reported AUROC} & \textbf{AUPRC / PPV} \\
\midrule
\textbf{TREWScore} (2015) \cite{henry2015trewscore} & Cox Proportional Hazards & No & Yes & No & Yes (ICU) & 0.830 & \textit{Not Reported} \\
\textbf{Horng et al.} (2017) \cite{horng2017triage} & SVM / BoW Triage Trigger & \textbf{Yes} & No (Static) & Yes (BoW/LDA) & No (Internal ED) & 0.850 & \textit{Not Reported} \\
\textbf{PhysioNet Challenge} (2020) \cite{reyna2020physionet} & Multi-Algorithm Benchmark & No & Yes & No & Yes (Hidden ICU) & \textit{Utility Score} & \textit{Not Reported} \\
\textbf{Zhang et al.} (2020) \cite{zhang2020interpretable} & Interpretable LSTM & No & Yes & No & No (Internal ED) & 0.890 & \textit{Not Reported} \\
\textbf{Epic Sepsis Model} (2021) \cite{wong2021epic} & Proprietary Penalized LR & No & Yes & No & Yes (Hospital-Wide) & $\sim 0.630$ & PPV: $\sim 0.120$ \\
\textbf{COMPOSER} (2021) \cite{shashikumar2021composer} & Deep Conformal Prediction & No & Yes & No & Yes (ED/ICU) & 0.910--0.950 & \textit{Not Reported} \\
\textbf{Tang et al.} (2024) \cite{tang2024timeseries} & CNN / LSTM-Transformer & No & Yes & No & No (Internal ICU) & 0.964 & \textit{Not Reported} \\
\textbf{qSepsis} (2025) \cite{jiang2025sepsisml} & Static XGBoost / LR & \textbf{Yes} & No (Static) & No & Yes (MIMIC-IV-ED) & 0.766 & PPV: 0.052 \\
\textbf{COMPOSER-LLM} (2025) \cite{shashikumar2025composer_llm} & LLM Extraction + Labs/Vitals & No & Yes & Yes (Explicit) & Yes (Prospective) & 0.930 & PPV: 0.529 (@ 72\% Sens) \\
\midrule
\textbf{SEER (Proposed)} & \textbf{Tri-Modal Meta-Ensemble} & \textbf{Yes} & \textbf{Yes (GRU-D)} & \textbf{Yes (TriageCLIP)} & \textbf{Yes (eICU, MC-MED)} & \textbf{0.909 (MIMIC-IV)} & \textbf{AUPRC: 0.263 (MIMIC-IV)} \\
 & & & & & & \textbf{0.697 (Stanford External)} & \textbf{PPV: 0.071 (@ 85\% Sens)} \\
 & & & & & & \textbf{0.700 (eICU External)} & \textbf{PPV: 0.103 (@ 75\% Sens)} \\
 & & & & & & & \textbf{PPV: 0.297 (@ 36\% Sens)} \\
\bottomrule
\end{tabular}%
}
\vspace{0.4em}
\begin{minipage}{\textwidth}
\footnotesize \textit{Note:} Performance metrics for external studies are taken directly from their respective publications. Prior to SEER, existing models either required delayed laboratory blood panels or relied on static vital-sign snapshots without combining continuous temporal decay, deep clinical language representations, and multi-center external validation under real-world class imbalance.
\end{minipage}
\end{table*}

\subsection{Clinical Utility and Multi-Tier Operational Impact}
\begin{figure}[htbp]
    \centering
    \includegraphics[width=\textwidth]{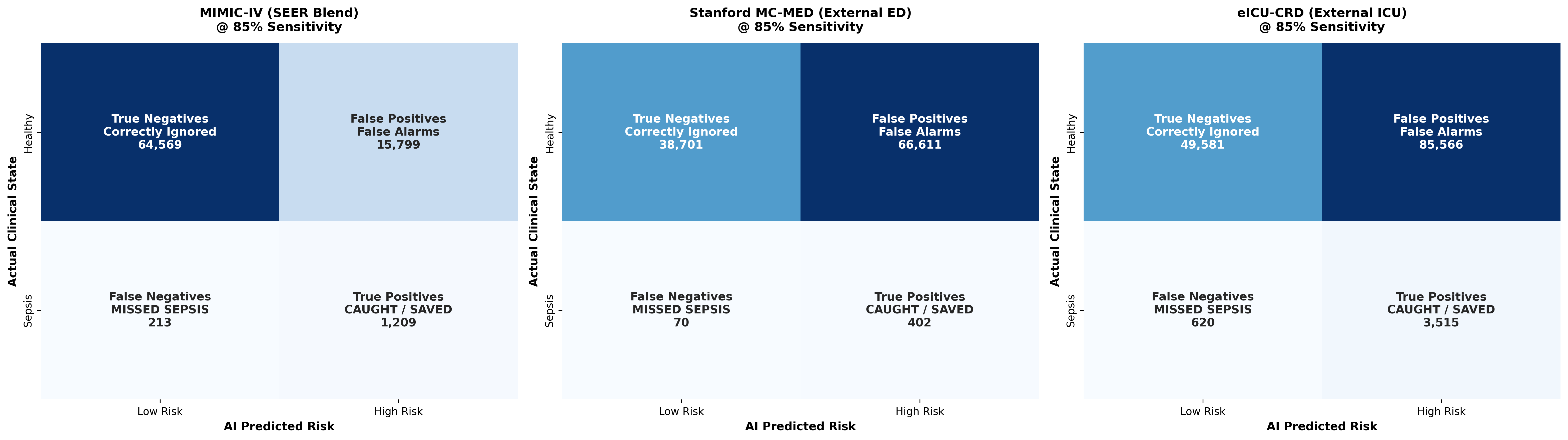}
    \caption{\textbf{Clinical Confusion Matrices calibrated to an 85\% Sensitivity Screening Threshold (Tier 1).} Evaluation across internal validation (MIMIC-IV) and external validation cohorts (Stanford MC-MED and eICU-CRD) at the 85\% sensitivity operating point.}
    \label{fig:confusion}
\end{figure}

Because different clinical environments prioritize different trade-offs between sensitivity and false-alarm burden, 
we evaluated SEER across four operational probability thresholds on the MIMIC-IV validation cohort ($N = 81,790$, Table \ref{tab:tiers}):

\begin{itemize}
    \item \textbf{Tier 1 (High-Sensitivity Screening Mode, 85.0\% Sensitivity):} Designed as a broad safety net where missing a sepsis case is unacceptable. As shown in Figure \ref{fig:confusion}, SEER captures 1,209 of 1,422 true sepsis cases while correctly ignoring 64,569 healthy patients (80.3\% specificity, 99.67\% negative predictive value [NPV]), yielding a PPV of 7.11\% (4.1$\times$ lift over the 1.74\% baseline).
    \item \textbf{Tier 2 (Balanced Triage Mode, 75.0\% Sensitivity):} Increases specificity to 88.4\% and cuts false alarms from 15,799 to 9,318, achieving a PPV of 10.27\% (5.9$\times$ lift) and 99.50\% NPV.
    \item \textbf{Tier 3 (Moderate Triage Mode, 65.0\% Sensitivity):} Achieves 92.7\% specificity with a PPV of 13.67\% (7.9$\times$ lift).
    \item \textbf{Tier 4 (High-Precision Confirmation Mode, 29.7\% PPV):} Configured for high-confidence escalation at 98.5\% specificity, where nearly 1 out of every 3 alerts represents a true future sepsis case (PPV 29.67\%, a 17.1$\times$ lift over baseline).
\end{itemize}

\begin{table}[htbp]
\centering
\caption{SEER Operational Performance Across Four Clinical Triage Threshold Tiers on MIMIC-IV ($N = 81,790$; 1.74\% Baseline Prevalence)}
\label{tab:tiers}
\resizebox{\textwidth}{!}{%
\begin{tabular}{lcccccc}
\toprule
\textbf{Operational Triage Tier} & \textbf{Sensitivity} & \textbf{Specificity} & \textbf{Precision (PPV)} & \textbf{Precision Lift} & \textbf{NPV} & \textbf{TP / FP Alerts} \\
\midrule
\textbf{Tier 1: High-Sensitivity Screening} & 85.0\% & 80.3\% & 7.11\% & 4.1$\times$ & 99.67\% & 1,209 / 15,799 \\
\textbf{Tier 2: Balanced Triage Mode} & 75.0\% & 88.4\% & 10.27\% & 5.9$\times$ & 99.50\% & 1,067 / 9,318 \\
\textbf{Tier 3: Moderate Triage Mode} & 65.0\% & 92.7\% & 13.67\% & 7.9$\times$ & 99.34\% & 925 / 5,842 \\
\textbf{Tier 4: High-Precision Alert} & 35.7\% & 98.5\% & \textbf{29.67\%} & 17.1$\times$ & 98.86\% & 507 / 1,202 \\
\bottomrule
\end{tabular}%
}
\end{table}

On the external eICU-CRD cohort (Figure \ref{fig:confusion}, Right), forcing the ensemble to maintain an 85\% sensitivity target in a heavily medicated ICU population without triage text captured 3,515 sepsis cases while incurring 85,566 false positives (36.7\% specificity), illustrating the practical impact of ICU treatment confounding and the value of unstructured triage text in suppressing false alarms.

\begin{figure}[H]
    \centering
    \includegraphics[width=\textwidth]{"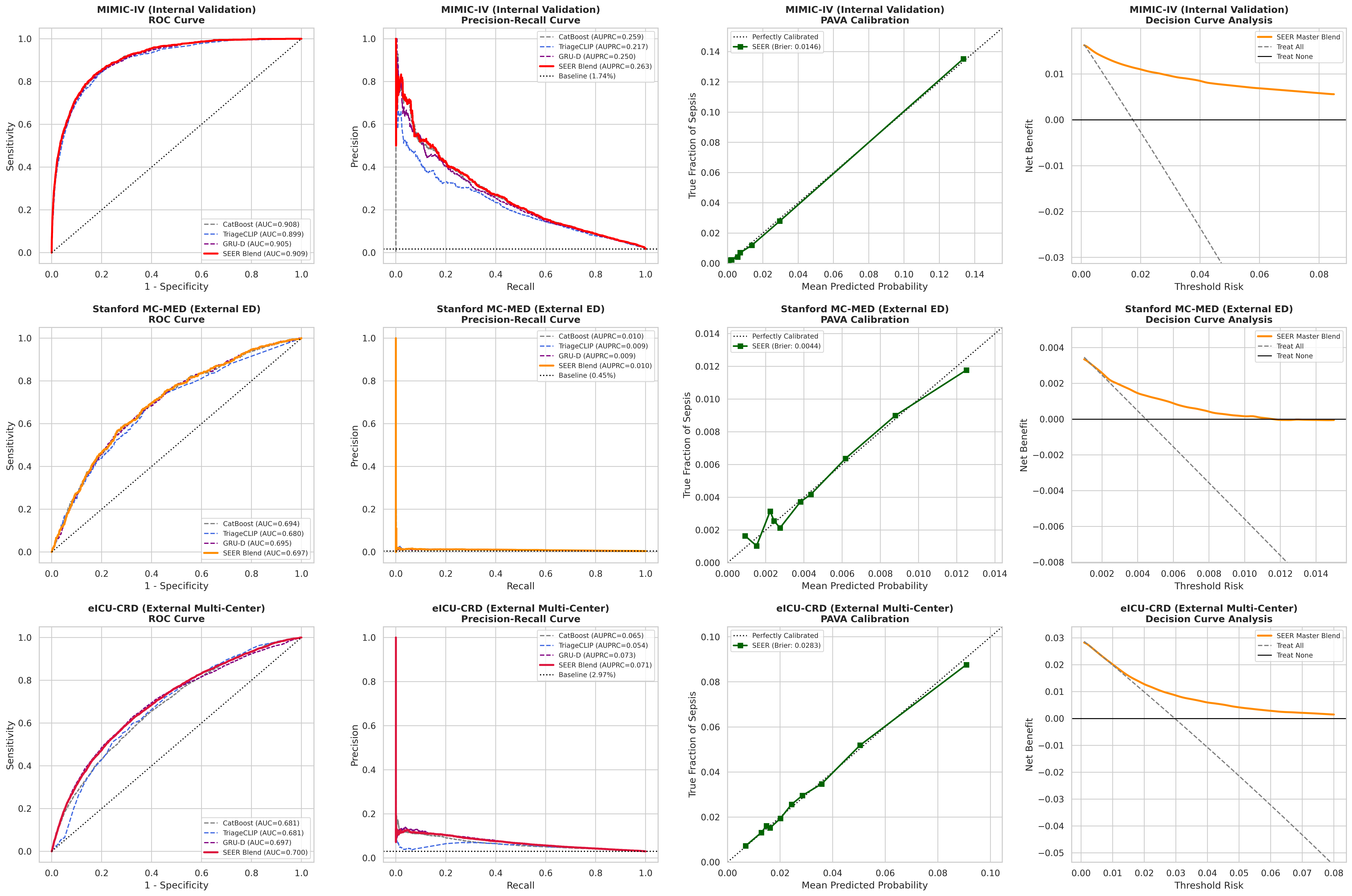"}
    \caption{\textbf{Comprehensive Multi-Cohort Clinical Evaluation of SEER.} \textbf{Top Row (MIMIC-IV Internal Validation):} SEER achieves strong discrimination (AUROC 0.909) and precision-recall performance (AUPRC 0.263), with PAVA isotonic calibration (Brier score 0.0146) translating into positive net benefit in Decision Curve Analysis. \textbf{Middle Row (Stanford MC-MED External ED):} Cross-hospital ED generalization (AUROC 0.697, Brier score 0.0045). \textbf{Bottom Row (eICU-CRD External ICU):} Multi-center ICU evaluation under domain shift (AUROC 0.700, AUPRC 0.071), maintaining positive net clinical benefit across triage thresholds.}
    \label{fig:8panel_evaluation}
\end{figure}

A comprehensive visual summary of discrimination, isotonic calibration, and Decision Curve Analysis across all cohorts is shown in Figure \ref{fig:8panel_evaluation}. Across clinically actionable risk thresholds, SEER maintains a strictly positive net clinical benefit over ``treat all'' and ``treat none'' strategies.

\section{Discussion}
The primary objective of this study was to identify patients at risk of developing sepsis before clinical 
deterioration occurs, using only non-invasive bedside information available within the first 30 minutes of 
arrival. Achieving this required strict cohort curation to prevent data leakage. Because many patients 
presenting to the ED already fulfill sepsis criteria upon arrival or receive immediate empirical antibiotics, 
we excluded encounters with clinician suspicion or sepsis onset within the first 4 hours of arrival and 
evaluated incident sepsis occurring between 4 and 48 hours post-arrival. Furthermore, rather than artificially 
balancing the dataset by downsampling healthy encounters, we trained and validated our models on the natural 
1.74\% sepsis prevalence to reflect routine clinical triage.

Developing the final mixture-of-experts architecture was a thorough process in which we evaluated multiple 
algorithms to maximize both precision and clinical versatility. Among the static tabular models, CatBoost 
performed best on MIMIC-IV 30-minute vital signs and demographics, achieving an AUROC of 0.908 and an AUPRC of 
0.259. The selected features included heart rate, blood pressure, body temperature, age, sex, and derived 
clinical super-features such as the Age-Adjusted Shock Index, which capture combined physiological effects. On 
external validation across 105,784 Stanford MC-MED encounters and 139,282 eICU-CRD encounters, CatBoost 
maintained AUROCs of 0.694 and 0.681, respectively, outperforming traditional bedside scoring rules.

Our goal in adding the second and third experts was to make the framework versatile across clinical scenarios 
where individual data modalities are missing or uninformative. Replacing simple lexical features with frozen 
GatorTron-base (345M) embeddings and aligning them with physiological vitals via a Tabular ResNet and LightGBM 
in TriageCLIP achieved a strong standalone AUROC of 0.899 and AUPRC of 0.217 on MIMIC-IV, while enabling 
zero-shot semantic projection on the text-deficient eICU-CRD cohort (AUROC 0.681). Similarly, our padding-safe, 
velocity-aware GRU-D network achieved an AUROC of 0.905 and AUPRC of 0.250 on MIMIC-IV, and proved its 
specialized value in the continuous-monitoring eICU-CRD cohort where triage notes are absent and static vitals 
are masked by supportive medications, achieving the highest single-expert performance (0.697 AUROC, 0.073 AUPRC). 
Combining all three experts via derivative-free Nelder-Mead optimization ($w_1 = 0.308, w_2 = 0.343, w_3 = 0.349$) 
outperformed every individual specialist across all three cohorts, reaching 0.909 AUROC / 0.263 AUPRC on 
MIMIC-IV, 0.697 AUROC on Stanford MC-MED, and 0.700 AUROC on eICU-CRD. Depending on a clinic's needs, SEER can 
operate as a high-sensitivity safety net (85.0\% sensitivity, 80.3\% specificity, 99.67\% NPV) or as a 
high-precision confirmation trigger (98.5\% specificity, 29.67\% PPV) where nearly 1 out of every 3 alerts 
identifies a patient who will subsequently develop sepsis (Table \ref{tab:tiers}).

\subsection{Interpretation of Findings in Context}
Our experimental results show that combining continuous vital-sign trajectories and engineered physiological 
ratios with triage text embeddings yields substantially better discrimination than static bedside features alone. 
In our baseline experiments on MIMIC-IV, traditional rules (qSOFA, SIRS, Shock Index, and NEWS2/MEWS) achieved 
AUROCs of 0.683--0.835 and AUPRCs of 0.098--0.155 (and only 0.548--0.628 AUROC on Stanford MC-MED). By 
integrating velocity-aware temporal decay modeling (GRU-D) and semantic text representations (TriageCLIP), SEER 
increased internal discrimination to 0.909 AUROC and 0.263 AUPRC, approaching the discriminative range of 
laboratory-dependent frameworks such as COMPOSER and COMPOSER-LLM (0.910--0.930 AUROC) 
\cite{shashikumar2021composer, shashikumar2025composer_llm} without requiring blood draws. While 
laboratory-equipped ICU/ED systems achieve higher positive predictive values by incorporating delayed laboratory 
panels and higher-prevalence populations, SEER provides an immediate, lab-free risk stratification tool within 
30 minutes of arrival that achieves a 17.1$\times$ precision lift (29.7\% PPV) in high-precision mode and a 
4.1$\times$ lift (99.67\% NPV) at 85\% sensitivity.

\subsection{Model Explainability and Real-World Deployability}
\begin{figure}[htbp]
    \centering
    \includegraphics[width=0.9\textwidth, trim=0 0 0 28, clip]{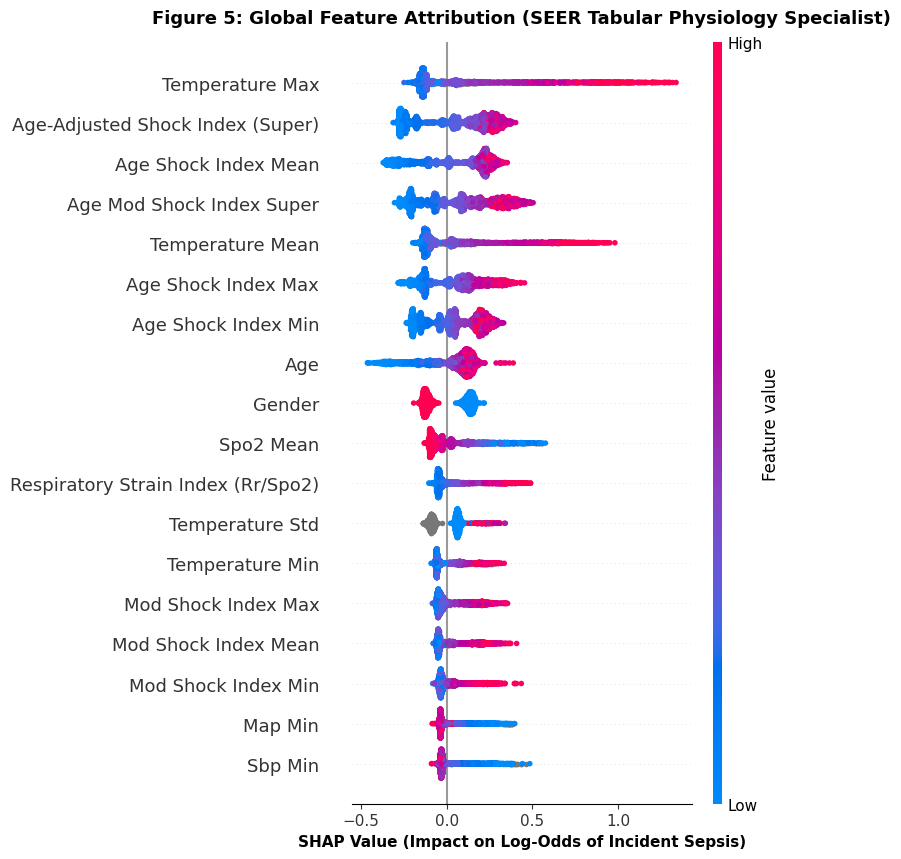}
    \caption{\textbf{SHAP Global Summary of the Physiological Expert.} Features are ranked top-to-bottom by their overall impact on the model's 30-minute sepsis prediction. Each dot represents a single patient. The color indicates the raw value of the feature (red = high, blue = low), and the horizontal position shows whether that feature pushed the patient's risk up (right) or down (left).}
    \label{fig:shap}
\end{figure}

For a predictive model to actually be adopted in a low-resource clinical environment, it must not require 
expensive on-premise hardware, and clinicians must be able to understand why it is triggering an alert. 
While our architecture incorporates a 345-million-parameter GatorTron language model alongside a GRU-D 
network and gradient-boosted decision trees (CatBoost and LightGBM), it is designed for practical 
cloud-based deployment. In low-resource clinics equipped with basic internet connectivity, a nurse or 
clinician simply enters the patient's 30-minute vital signs and brief chief complaint into a lightweight 
web interface, while the heavy GatorTron text encoding and ensemble inference execute in milliseconds on a 
central cloud server---requiring zero local GPUs or specialized bedside hardware. Furthermore, in 
completely offline environments where hosting the 345M language model is infeasible, the framework can fall 
back to its standalone CatBoost physiological specialist or zero-shot Tabular ResNet projection, which 
require minimal memory and run natively on any standard laptop CPU.
More importantly, relying on decision trees allows us to look under the hood. Unlike deep neural networks, which act as opaque black boxes, tree-based models can be decoded using SHapley Additive exPlanations (SHAP). Figure \ref{fig:shap} visualizes the exact clinical logic our physiological expert used to predict sepsis across the validation cohort.

Looking at the SHAP summary plot (Figure \ref{fig:shap}) reveals two crucial insights about how the model 
thinks. First, the model relies entirely on pure human pathophysiology. Administrative variables were strictly 
excluded to prevent data leakage, and the most impactful raw features were temperature deviations (such as 
\texttt{temperature\_max}). 

Second, the chart proves the value of our engineered clinical ``super-features.'' Rather than relying solely 
on isolated vital signs, the model heavily utilized calculated ratios like the Age-Adjusted Shock Index 
(\texttt{age\_shock\_index\_super}). As shown in the plot, high values in these critical indices (red dots) 
strongly pushed predictions to the right (higher sepsis risk), aligning perfectly with medical pathophysiology 
where compensatory tachycardia coupled with vasodilation is a hallmark of early septic shock. This confirms 
that the model did not just memorize hospital administrative patterns; it learned true human physiology, 
fostering vital transparency and clinical trust.

\subsection{Limitations and Domain Shift}
Despite these promising results, this study has several notable limitations. First, the models were derived and 
validated using retrospective, de-identified electronic health record data; consequently, prospective clinical 
trials are necessary to confirm real-time operational efficacy and physician adherence. Second, because 
low-resource environments lack the serial laboratory panels required to compute continuous SOFA scores at 
initial triage, ground-truth sepsis onset was defined using the Sepsis-3 clinical suspicion dyad 
($\min(T_{\text{culture}}, T_{\text{antibiotic}})$) paired with hospital sepsis diagnoses within a 4-to-48-hour 
post-arrival horizon.

Third, it is important to recognize that sepsis presents across a wide clinical spectrum, and SEER is 
specifically designed for cryptic, delayed-onset sepsis rather than all presentations of sepsis. To prevent 
target leakage, we intentionally excluded patients who arrived in overt septic shock or triggered clinical 
suspicion within the first 4 hours of arrival. Consequently, our training cohort did not include obvious, 
immediately treated sepsis cases. In clinical practice, SEER is not intended to replace a physician's 
immediate clinical judgment for patients arriving in overt shock, who are already easily identified at 
triage; rather, it serves as an early-warning safety net for the undifferentiated patients who appear 
deceptively stable during the first 30 minutes but deteriorate hours later.

Fourth, our dual external validation highlighted the profound challenge of cross-hospital generalization 
under extreme class imbalance and clinical domain shift. While SEER achieved strong internal discrimination 
on MIMIC-IV (AUROC 0.909, AUPRC 0.263), performance moderated on external validation across Stanford MC-MED 
(AUROC 0.697, AUPRC 0.010) and the multi-center eICU-CRD cohort (AUROC 0.700, AUPRC 0.071). Transparently, 
under Stanford MC-MED's ultra-low 0.45\% delayed-sepsis prevalence, maintaining an 85\% sensitivity screening 
threshold captured 402 of 472 sepsis cases while incurring 68,337 false positives (35.1\% specificity, 
Figure \ref{fig:confusion}, Middle). However, this reflects the extraordinary difficulty of predicting delayed 
sepsis 4 to 48 hours in advance using only 30 minutes of lab-free arrival data in an external health system: 
despite testing numerous machine learning and deep learning approaches, no other model or clinical score 
performed better on this cohort, with established bedside tools collapsing to near-random discrimination 
(qSOFA AUROC 0.548; SIRS 0.589; NEWS2 0.628). Similarly, in the eICU-CRD cohort, patients are already critically 
ill and receiving vasoactive infusions and mechanical ventilation that pharmacologically mask static hypotension. 
We hope that future research---incorporating local site-specific recalibration, continuous waveform features, 
and federated multi-hospital training---can build upon this benchmark to further increase external precision and 
reduce false-alarm burden.

Finally, it must be emphasized that the current iteration of this ensemble represents a foundational, 
proof-of-concept prototype rather than a fully mature clinical product. Although the architecture demonstrates 
strong retrospective discriminative capacity using strictly 30-minute arrival data without laboratory results, 
the model remains in a ``raw'' algorithmic state. Extensive future research is required to prospectively 
validate these algorithms in a live triage environment, evaluate human-computer interaction (HCI) factors 
among active nursing staff, and prove its ultimate efficacy in a randomized clinical trial before it can be 
safely integrated into standard medical practice.

\bibliographystyle{unsrt}
\bibliography{references}

\end{document}